\documentclass[letterpaper]{article} 
\usepackage{aaai2027}  
\usepackage[hyphens]{url}  
\usepackage{graphicx} 
\usepackage{natbib}  
\usepackage{caption} 
\usepackage{algorithm}
\usepackage{algorithmic}

\usepackage{newfloat}
\usepackage{listings}
\DeclareCaptionStyle{ruled}{labelfont=normalfont,labelsep=colon,strut=off} 
\floatstyle{ruled}
\newfloat{listing}{tb}{lst}{}
\floatname{listing}{Listing}

\usepackage{booktabs}

\title{Context Bounded Plans for Hierarchical Task Networks}
\author{
    A. R. Balasubramanian\corresponding
}
\affiliations{
    Max Planck Institute for Software Systems (MPI-SWS)\\
    Kaiserslautern, Germany\\
    bayikudi@mpi-sws.org
}

\usepackage{amsthm}
\usepackage{amsmath}
\usepackage{amssymb}

\theoremstyle{definition}
\newtheorem{definition}{Definition}
\newtheorem{theorem}{Theorem}
\newtheorem{lemma}{Lemma}

\newtheorem{example}{Example}
\newtheorem{remark}{Remark}
\newtheorem{corollary}{Corollary}

\usepackage{todonotes}

\newcommand{\tn}{\textit{tn}}
\newcommand{\precm}{\textrm{prec}^-}
\newcommand{\precp}{\textrm{prec}^+}
\newcommand{\add}{\textrm{eff}^+}
\newcommand{\del}{\textrm{eff}^-}
\newcommand{\act}[1]{\xrightarrow{#1}}
\newcommand{\taskspace}{\mathbb{T}}

\newcommand{\tr}{\textrm{tr}}
\newcommand{\Act}{\textrm{Act}}

\begin{document}

\maketitle

\begin{abstract}
Hierarchical Task Network Planning (HTN Planning) is a well-studied framework for planning that allows to express complex constraints on the solutions of the underlying domain. Because of its expressive power, the plan existence problem for HTN planning is known to be undecidable. To overcome this undecidability barrier, various restrictions and relaxations have been studied for the problem. In this paper, we propose a new infinite family of under-approximations for the problem, which we call $K$-context bounded planning (one for each $K \in \mathbb{N}$). We show that 0-context bounding already generalizes totally-ordered HTN. Furthermore, we show that this family converges in the limit, i.e., an HTN problem has a plan iff there is some $K$ such that there is a $K$-context bounded plan for it. Finally, we show that $K$-context bounded plan existence is EXP-complete for any $K$, thereby generalizing the result for totally-ordered HTNs. In addition, we also study various subclasses of HTN planning and show that $K$-context bounded plan existence is PSPACE-complete for all of them.
\end{abstract}


\section{Introduction}

Hierarchical Task Network (HTN) planning is a popular and expressive planning
framework in which compound tasks are recursively decomposed into subtasks 
until only primitive actions
remain. These primitive actions are then ordered according to certain constraints to obtain an executable plan~\cite{ErolHN96,BercherAH19}. The expressive power of HTN planning 
comes at a price: plan existence for HTN planning is undecidable in general~\cite{ErolHN96}. 
Consequently, a large body of work has sought decidable fragments, either by
\emph{restricting} the class of allowed problems~\cite{ErolHN96,AlfordSKN12,AlfordBA15} or by \emph{relaxing} the notion of a solution~\cite{GeierB11,HollerBB20}.

In this paper we introduce a new infinite family of \emph{under-approximations} for HTN planning which we call \emph{$K$-context bounded planning} (one for each $K \in \mathbb{N}$). 
The idea is that whenever a compound task is decomposed, we would ideally like to carry out all of the primitive actions resulting out of it in one contiguous block of the final plan. However, this
is not always possible and so $K$-context bounded planning permits the primitive actions of each task to be
\emph{paused} at most $K$ times, i.e., to appear in at most $K+1$ contiguous blocks of the
plan. This family of under-approximations is well-behaved in two respects. It is \emph{sound and complete in the
	limit}: an HTN problem has a plan if and only if it has a $K$-context bounded plan for
some $K$. Furthermore, the base case of $K = 0$ already covers the class of totally-ordered HTN problems. 

Our main result is that, in contrast to the undecidability of the unrestricted problem, $K$-context bounded plan existence is \emph{decidable} and EXP-complete for every $K$. 
We also show that the complexity of context bounded planning drops even further to PSPACE-complete
for several well-studied fragments, such as one-hole-digging and tail-recursive HTNs (and hence also their subclasses such as acyclic, regular and linear). Our results are summarized in Table~\ref{tab:results}.

The above properties of context bounded planning make it attractive for several reasons. First, beyond just restoring decidability, running 
the algorithm for $K$-context bounded planning for $K = 0, 1, \dots,$ yields an \emph{anytime semi-decision procedure} that returns a plan (if one exists) at the least context bound. This mirrors how bounded context switching is used to expose bugs reachable with few context switches (but possibly long runs) in concurrent-program verification~\cite{QadeerR05,MusuvathiQ07}. Furthermore, context bounded planning closes the gap between partially-ordered and totally-ordered planning: for every class in Table~\ref{tab:results}, partially-ordered $K$-context bounded planning lies in the same complexity class as the totally-ordered restriction of that class. By moving to bounded context switching, we thus gain the expressive freedom of partial order, whilst still maintaining the algorithmic complexity of total orders.


\begin{table}[t]
	\centering
	\small
	\setlength{\tabcolsep}{4.5pt}
	\begin{tabular}{@{}lcc@{}}
		\toprule
		\textbf{Problem Class} & \textbf{Unrestricted} & \textbf{$K$-CBP} \\
		\midrule
		General HTNs                    & Undecidable   & EXP-c    \\
		Tail-recursive                  & EXPSPACE-c  & PSPACE-c \\
		One-hole-digging ($\mathbb{H}$) & ACKERMANN-c  & PSPACE-c \\
		Acyclic                         & NEXPTIME-c   & PSPACE-c \\
		Regular                         & PSPACE-c    & PSPACE-c \\
		Linear                          & PSPACE-c     & PSPACE-c \\
		\bottomrule
	\end{tabular}
	\caption{Complexity of plan existence. The ``$K$-CBP'' column is the $K$-context bounded planning problem
		studied in this paper, for any $K \ge 0$ (the same bounds hold when $K$ is given in unary as
		part of the input); ``-c''\ abbreviates ``-complete''. The unrestricted complexities are due
		to~\cite{ErolHN96} (undecidable; linear), \cite{AlfordBA15} (tail-recursive; acyclic),
		~\cite{Behnke24a}~($\mathbb{H}$) and~\cite{TangB26} (regular).}
	\label{tab:results}
\end{table}


\section{Preliminaries} \label{sec:prelims}

In this section, we recall the framework of HTN planning, which closely follows the formalisations given by~\cite{GeierB11, TangB26}.

The first definition that we shall recall regarding HTN planning is the notion of a \emph{task network}, which represents a collection of tasks (possibly with repetition) such that these tasks are all partially ordered. 
To distinguish between multiple copies of the same task, we assign ids to each copy. Two task ids  then represent the same task iff they are assigned the same task name. We now make this notion precise.
 
\begin{definition}
	A \emph{task network} $\tn$ over a set of task names $N$ is a tuple $\tn = (T,\prec,\alpha)$ where $T$ is a set of \emph{task ids}, $\prec$ is a strict partial order over $T$, and $\alpha : T \to N$ is a function that assigns a task name to each task id.
\end{definition}

Henceforth when the context is clear, we will simply refer to task ids as tasks.
The precise task ids in a task network are usually not important; only their corresponding names and the partial order among them matter. To this end, we say that two task networks $\tn = (T, \prec, \alpha)$ and $\tn' = (T', \prec', \alpha')$ are \emph{isomorphic} if there exists a bijection $\sigma: T \to T'$ such that
1) $\sigma$ preserves task names, i.e., for any $t \in T$, $\alpha(t) = \alpha'(\sigma(t))$ and
2) $\sigma$ preserves task order, i.e., for any $t_1, t_2 \in T$, $t_1 \prec t_2 \iff \sigma(t_1) \prec \sigma(t_2)$. We use $\taskspace_N$ to denote the set of all possible task networks over the task names $N$.

In the HTN planning framework, tasks come in two different kinds - \emph{primitive} and \emph{compound}.
A primitive task is essentially a single executable \emph{action} over the state of the model, as described by the following definition.

\begin{definition}
	Let $F$ be a finite set called \emph{facts}. A \emph{state} $s$ is any subset of facts, i.e., $s \in 2^F$. An \emph{action} is a tuple $a = (\precp(a),\precm(a),\add(a),\del(a)) \in 2^F \times 2^F \times 2^F \times 2^F$ where $\precp(a)$ is a \emph{positive precondition}, $\precm(a)$ is a \emph{negative precondition}, $\add(a)$ is a set of \emph{add effects} and $\del(a)$ is a set of \emph{delete effects}.
	
	We say that an action $a$ is \emph{executable} in a state $s$ if $\precp(a) \subseteq s$ and $\precm(a) \cap s = \emptyset$. If $a$ is executable in $s$ then the effect of executing $a$ in $s$ results in the new state $s' := (s \setminus \del(a)) \cup \add(a)$. 
\end{definition}

We now introduce the other variety of tasks, namely compound tasks. These are tasks that cannot be directly executed over states. Instead they first need to be decomposed (into other tasks) by means of \emph{decomposition methods} as defined below.

\begin{definition}
	A \emph{decomposition method} (or just decomposition) is a pair $m = (c,\tn)$ where $c$ is a task name and $\tn$ is a task network. Given two task networks $\tn_1 = (T_1,\prec_1,\alpha_1), \tn_2 = (T_2,\prec_2,\alpha_2)$ with $\alpha_1(t) = c$ for some $t \in T_1$, we say that $\tn_1$ can be decomposed into $\tn_2$ via $m$ using $t$ if the following conditions are satisfied: 
	\begin{itemize}
		\item There is a network $\tn' = (T',\prec',\alpha')$ that is isomorphic to $\tn$ such that $T' \cap T_1 =\emptyset$
		\item $T_2$ is obtained by substituting $t$ in $T_1$ by $T'$, i.e., $T_2 = (T_1 \setminus \{t\}) \cup T'$
		\item  $\alpha_2$ is simply the union of $\alpha'$ and $\alpha_1$ restricted to $T_1 \setminus \{t\}$, i.e., $\alpha_2 = \alpha_1|_{T_1 \setminus \{t\}} \cup \alpha'$
		\item $\prec_2$ puts every task in $T_1 \setminus \{t\}$ that was before (resp. after) $t$
		as before (resp. after) every task in $T'$ and orders all other pair of tasks according to $\prec_1$ and $\prec'$, i.e., 
		\begin{align*}
			\prec_2 &= \{(u,v) \in T_1 \times T' : u \prec_1 t\} \cup (\prec_1 \cap (T_1 \setminus \{t\})^2) \\ 
			&\cup \{(u,v) \in T' \times T_1 : t \prec_1 v\} \ \cup \prec' 
		\end{align*}
	\end{itemize}
	We denote such a decomposition step by $\tn_1 \act{m, t} \tn_2$ or simply by $\tn_1 \act{m} \tn_2$,
	when the precise $t$ is not important.
\end{definition}

We are now in a position to state the notion of an HTN planning domain as well as define an HTN planning problem.

\begin{definition}
	An \emph{HTN planning domain} (or simply domain) is a tuple $D = (F,N_P,N_C,\delta,M)$ where $F$ is a set of facts,
	$N_P, N_C$ are (disjoint) sets of primitive task names and compound task names respectively, 
	$\delta : N_P \to (2^F)^4$ assigns each primitive task name to an action over $F$, and
	$M \subseteq N_C \times \taskspace_{N_P \cup N_C}$ assigns each compound task name to a set of decomposition methods, each of which has a non-empty task network.
\end{definition}

In the definition above, we have assumed that decomposition methods only have non-empty task networks.
This is without loss of generality for the problems that we study in this paper (See~\cite{OndrckovaPB24}).

Using HTN planning domains, we can now concretely define HTN planning problems.

\begin{definition}
	An \emph{HTN planning problem} (or simply planning problem) is a tuple $(D,\tn_I,s_I,g)$ where $D = (F,N_P,N_C,\delta,M)$ is an HTN planning domain,
	$\tn_I \in \taskspace_{N_P \cup N_C}$ is an \emph{initial task network} consisting of only one task, $s_I \in 2^F$ is an \emph{initial state}
	and $g \in 2^F$ is a \emph{goal state}.
\end{definition} 

A task network is called \emph{primitive} if it contains only tasks with primitive names.
We can now state what it means to solve an HTN planning problem.

\begin{definition}	
	A primitive task network $\tn = (T,\prec,\alpha)$ is a \emph{solution} to the HTN planning problem $(D,\tn_I,s_I,g)$ with $D = (F,N_P,N_C,\delta,M)$ iff the following conditions are satisfied: 
	\begin{itemize}
		\item From $\tn_I$ it is possible to apply a sequence of decompositions to reach $\tn$, i.e., there exists networks $\tn_0,\dots,\tn_n$ and methods $m_1,\dots,m_n \in M$ such that $\tn_0 = \tn_I, \tn_n = \tn$ and $\tn_0 \act{m_1} \tn_1 \act{m_2} \tn_2 \dots \act{m_n} \tn_n$. 
		\item We can write $T$ as a sequence $(t_1,\dots,t_\ell)$ such that
		\begin{itemize}
			\item $(t_1,\dots,t_\ell)$ is a linearisation of $\prec$, i.e., if $t \prec t'$ then
			$t = t_i, t' = t_j$ for some $i < j$.
			\item Starting from the state $s_I$, we can execute $\delta(\alpha(t_1)), \delta(\alpha(t_2)), \dots, \delta(\alpha(t_\ell))$, in that order, to reach the state $g$.
		\end{itemize}
	\end{itemize}
\end{definition}

\begin{remark}
	In the definitions above, we have assumed that the initial task network of a planning problem contains only one task. This is without loss of generality, as the general case of many tasks in the initial network $\tn_I$ can be reduced to this case by adding a new compound task $c$ which decomposes to precisely $\tn_I$ and then making the task network containing just $c$ to be the new initial task network.
\end{remark}

Finally, for our purposes, we also need the notion of \emph{decomposition trees}. Roughly speaking, these are trees that are used to keep track of a sequence of decompositions (for instance of those from a solution). This notion has already been introduced in~\cite{GeierB11}. For our purposes, we define it in a slightly different (albeit equivalent) way, as compared to~\cite{GeierB11}.

\begin{definition}
	Let $D = (F,N_P,N_C,\delta,M)$ be a domain.
	A \emph{decomposition tree} is a tuple $(V,E,r,\prec,\alpha,\beta)$ where $(V,E,r)$ is a tree with vertex set $V$, edge set $E$ and root $r$, $\prec$ is a strict partial order on $V$, 
	$\alpha : V \to N_P \cup N_C$ maps each vertex to a task name and $\beta : V \to M$ is a partial function that assigns each inner vertex with a decomposition.
\end{definition}

We now associate a decomposition tree to each sequence of decompositions as follows.

\begin{definition}
	Let $\tn_0 \act{m_1,t_1} \tn_1 \act{m_2,t_2} \dots \act{m_n,t_n} \tn_n$ be a sequence of decompositions such that each $\tn_i = (T_i,\prec_i,\alpha_i)$ and
	$\tn_0$ has exactly one task $r$. We can assume without loss of generality that the tasks introduced by each decomposition are fresh, i.e., they do not appear in the earlier task networks. 
	The decomposition tree associated to this sequence is $\tr = (V,E,r,\prec,\alpha,\beta)$ where $V = \bigcup_{i=0}^n T_i$, the children of each $t_i$ are the tasks in $T_i \setminus T_{i-1}$ (i.e., the tasks that replace $t_i$), $\alpha = \bigcup_{i=0}^n \alpha_i$, $\beta(t_i) = m_i$ and $u \prec v$ iff there exist children $u',v'$ of some $t_i$ with $u' \prec_i v'$ such that $u$ (resp. $v$) is in the subtree of $u'$ (resp. $v'$).
	
	The \emph{task yield} $Y(v)$ of a vertex $v$ of $\tr$ is the set of leaves in the subtree of $\tr$ rooted at $v$. 
\end{definition}

A decomposition tree $\tr$ is called \emph{valid} for a task network $\tn$ if it is the decomposition tree of some sequence of decompositions that starts at $\tn$. We note that in a valid decomposition tree
if $u \prec v$ and $w$ is a descendant of $u$ then $w \prec v$ as well. 

We say that a decomposition tree $\tr = (V,E,r,\prec,\alpha,\beta)$ is a solution tree for an HTN planning problem $P = (D,\tn_I,s_I,g)$ if $\tr$ is valid for $\tn_I$, all the leaves of $\tr$ are primitive and there is a linearization $(t_1,\dots,t_\ell)$ of the leaves of $\tr$ w.r.t $\prec$ such that the linearization can be executed from $s_I$ to reach the goal state $g$. By definition, it is immediate to see that an HTN planning problem has a solution iff it has a solution tree.

With all of these notations set up, we are now in a position to state our main contribution of this paper in the next section, namely context bounded planning.


\section{Context Bounded Planning}

We begin by introducing the main problem that we will consider in this paper, namely the \emph{plan existence problem}. In this problem, we are given an HTN planning problem and we have to decide whether there is a solution (or equivalently a solution tree) for it. It is well-known that this problem is undecidable~\cite{ErolHN96}. A popular approach to handling the undecidability involves studying restricted fragments of the problem, trading expressivity for decidability. In this paper, we take an alternative approach: We consider the problem in its full generality and handle the undecidability by proposing a family of infinitely many \emph{under-approximations}, one for each natural number $K \ge 0$. We call this family \emph{$K$-context bounded planning} and we first motivate it with some intuition. 

Intuitively, in a valid decomposition tree $\tr$, the task yield of any vertex $t$ represents the pending tasks that need to be completed for $t$.  If we consider a linearization of the leaves of $\tr$, that corresponds to performing all the pending tasks in some order, one after another. If the task yield of $t$ appears in at most $K+1$ contiguous blocks in this order, then that means that we would only have to pause the task $t$ at most $K$ times, which we call a \emph{$K$-context bounded linearization} (where each context corresponds to each of the contiguous blocks) \footnote{This name is inspired by the same notion used in the theory of programming languages for verification of multi-threaded programs~\cite{QadeerR05}}. In particular, if $K = 0$, then every task has to be completely finished in one shot before picking any other task to be executed. We now make this precise as follows.

\begin{definition}
	Let $\tr = (V,E,r,\prec,\alpha,\beta)$ be a valid decomposition tree for $\tn$ and let $L = (t_1,\dots,t_\ell)$ be a linearization of all the leaves of $\tr$, according to the partial order $\prec$. A \emph{context block} of a vertex $v \in V$ in $L$ is a \emph{maximal} sequence $t_i,t_{i+1},\dots,t_j$ of consecutive elements of $L$, all of which are in $Y(v)$, i.e., 
	$t_i,t_{i+1},\dots,t_j \in Y(v)$, but $t_{i-1}, t_{j+1} \notin Y(v)$. We say that $L$ is a \emph{$K$-context bounded linearization} if every vertex $v \in V$ has at most $K+1$ context blocks in $L$.
\end{definition}

A valid decomposition tree $\tr = (V,E,r,\prec,\alpha,\beta)$ for $\tn_I$ is said to be a $K$-context bounded solution tree (or simply $K$-context bounded solution) for a planning problem $P = ((F,N_P,N_C,\delta,M),\tn_I,s_I,g)$ if there is a $K$-context bounded linearization $(t_1,\dots,t_\ell)$ of $\tr$ such that each $t_i$ is a primitive task and 
starting from $s_I$ we can execute the actions $\delta(\alpha(t_1)),\delta(\alpha(t_2)),\dots,\delta(\alpha(t_\ell))$, in that order, to reach the goal state $g$. We now illustrate the notion of $K$-context boundedness using an example.

\begin{figure}[t]
	\centering
	\begin{tikzpicture}[x=1.5cm,y=1cm,
		inner/.style={draw,circle,inner sep=1.5pt,minimum size=5.5mm,font=\small},
		leafA/.style={draw,rounded corners=2pt,fill=black!18,inner sep=2.5pt,minimum height=5mm,font=\small},
		leafB/.style={draw,rounded corners=2pt,inner sep=2.5pt,minimum height=5mm,font=\small},
		st/.style={font=\scriptsize,inner sep=1pt}]
		\node[inner] (S) at (2,2.5) {$S$};
		\node[inner] (A) at (1,1.45) {$A$};
		\node[inner] (B) at (3,1.45) {$B$};
		\node[leafA] (a1) at (0,0) {$\Act_{a_1}$};
		\node[leafB] (b1) at (1,0) {$\Act_{b_1}$};
		\node[leafA] (a2) at (2,0) {$\Act_{a_2}$};
		\node[leafB] (b2) at (3,0) {$\Act_{b_2}$};
		\node[leafA] (a3) at (4,0) {$\Act_{a_3}$};
		\draw (S) -- (A); \draw (S) -- (B);
		\draw (A) -- (a1.north); \draw (A) -- (a2.north); \draw (A) -- (a3.north);
		\draw (B) -- (b1.north); \draw (B) -- (b2.north);
		\node[st] (s0) at (-0.5,-0.75) {$\{a_1\}$};
		\node[st] (s1) at (0.5,-0.75) {$\{a_1\}$};
		\node[st] (s2) at (1.5,-0.75) {$\{a_2\}$};
		\node[st] (s3) at (2.5,-0.75) {$\{a_2\}$};
		\node[st] (s4) at (3.5,-0.75) {$\{a_3\}$};
		\node[st] (s5) at (4.5,-0.75) {$\{a_3\}$};
		\foreach \u/\v in {s0/s1,s1/s2,s2/s3,s3/s4,s4/s5} {\draw[->,>=stealth,line width=0.3pt] (\u) -- (\v);}
	\end{tikzpicture}
	\caption{The decomposition tree of Example~\ref{ex:strict} for $K = 2$. Its leaves are arranged according to the linearization given in the example and the states reached while executing this linearization are given below the leaves. The vertex labelled by $A$ has three context blocks (shaded) and the vertex labelled by $B$ has two context blocks.}
	\label{fig:example}
\end{figure}
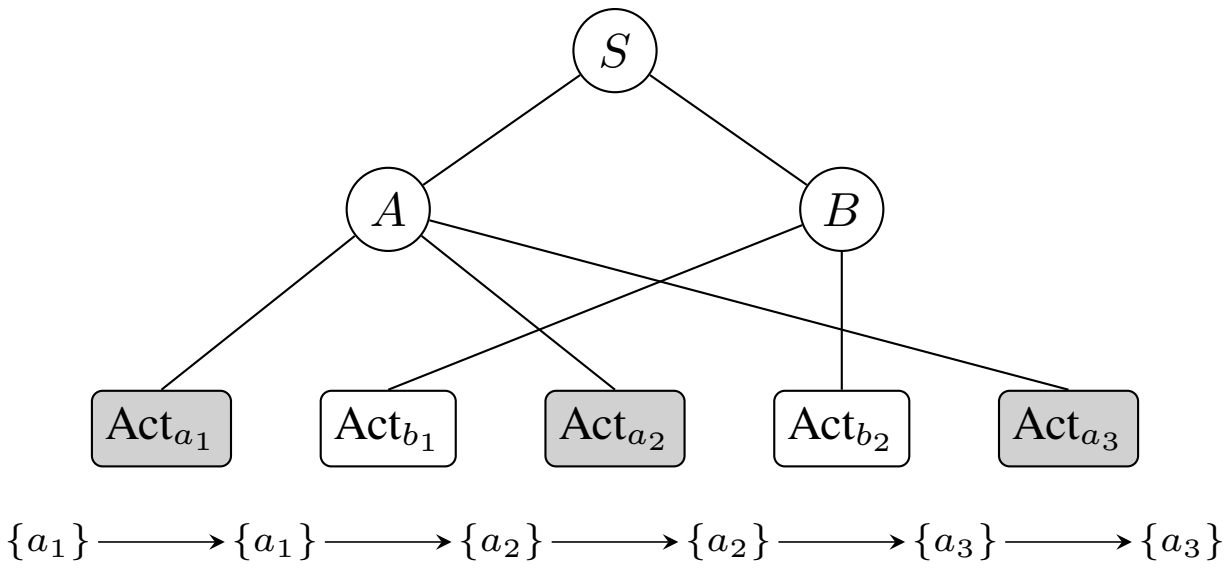

\begin{example}\label{ex:strict}
	Fix a $K \ge 1$. Consider $D = (F,N_P,N_C,\delta,M)$ where $F = \{a_1,a_2,\dots,a_{K+1}\}$, $N_P = \{\Act_{a_1},\Act_{a_2},\dots,\Act_{a_{K+1}},\Act_{b_1},\dots,\Act_{b_{K}}\}, N_C = \{A, B, S\}$, 
	$\delta(\Act_{a_i}) = (\{a_i\},\emptyset,\emptyset,F \setminus \{a_i\}), 
	\delta(\Act_{b_i}) = (\{a_i\},\emptyset,\{a_{i+1}\},\{a_i\})$ and $M$ contains the following three methods: $m_S$ decomposes $S$ into two unordered tasks with names $A$ and $B$, $m_A$ decomposes $A$ into $K+1$ unordered tasks with names $\Act_{a_1},\dots,\Act_{a_{K+1}}$ and $m_B$ decomposes $B$ into $K$ unordered tasks with names $\Act_{b_1},\dots,\Act_{b_{K}}$.
	
	Suppose our initial task network $\tn_I$ contains a single task with name $S$, our 
	initial state $s_I$ is $\{a_1\}$ and our goal state $g$ is $\{a_{K+1}\}$. 
	We can decompose the task $S$ using $m_S$ and then decompose the two resulting tasks using $m_A$ and $m_B$ respectively to
	get a decomposition tree whose leaves $t_1, t_2, \dots, t_{K+1}, t_1',t_2',\dots,t_{K}'$ are labelled by $\Act_{a_1},\dots,\Act_{a_{K+1}},\Act_{b_1},\dots,\Act_{b_{K}}$ (see Figure~\ref{fig:example}). The linearization 
	$(t_1,t'_1,t_2,t'_2,\dots,t'_{K},t_{K+1})$ of these leaves can be executed from $s_I$ to reach $g$ and the vertex labelled by $A$ (resp. $B$) has exactly $K+1$ (resp. $K$) context blocks in it. This shows that we have a $K$-context bounded solution for this HTN problem. 
	
	Furthermore, notice that the tasks $\Act_{a_i}$ and $\Act_{b_i}$ require $a_i$ to be present as a precondition and $\Act_{b_i}$ replaces $a_i$ with $a_{i+1}$. Hence in any solution tree,  
	every $\Act_{a_i}$ task must be immediately followed by the $\Act_{b_i}$ task for any $i < K+1$. Since the $\Act_{a_i}$ tasks are obtained by decomposing the compound task $A$, this necessarily means that the solution tree cannot be $K'$-context bounded for any $K' < K$. In particular, this shows that the family of context-bounded under-approximations is strict, i.e., increasing the context bound strictly increases the set of planning problems for which we can find a solution.
\end{example}

Now, before we present our algorithm for deciding the existence of $K$-context bounded solutions, we make some general observations. 

\begin{remark}\label{remark:totally-ordered}
	An HTN planning problem is called \emph{totally-ordered} if all the task networks appearing in it
	are totally-ordered, i.e., if $(T,\prec,\alpha)$ is a task network in the HTN planning problem, then
	$\prec$ is totally-ordered. As has been pointed out in~\cite[Proposition 1]{BartakOBB21}, any solution for a totally-ordered
	HTN planning problem necessarily needs to be a 0-context bounded solution. 
Hence, our notion of $K$-context bounded solutions can be seen as an extension of totally-ordered planning problems.
\end{remark}

\begin{remark}\label{remark:sound-complete}
	It is immediately clear from the definition that an HTN planning problem has a solution iff
	it has a $K$-context bounded solution for some $K \ge 0$. (Indeed, any $K$-context bounded solution is also a solution and any solution with $n$ primitive tasks is an $n$-context bounded solution).
	Hence, context bounded solutions provide a \emph{sound and limit-complete} way of checking the existence of solutions for problems, i.e., assuming a plan exists, there is at least one $K$ for which we will succeed in finding a $K$-context bounded solution.
\end{remark}

We now describe our algorithm for computing $K$-context bounded solutions for HTN planning problems for any $K$.

\section{Complexity of Context Bounded Planning}
 
The \emph{$K$-context bounded plan existence problem} is to decide if a given planning problem
has a $K$-context bounded solution. Our main result of this paper is to show that the $K$-context bounded plan existence problem is decidable and in fact, EXP-complete for any $K \ge 0$.
To prove this result, we set up some notation and prove two intermediate key lemmas. 

\subsubsection*{Partial Solutions} For our first lemma, we generalize the notion of $K$-context bounded solutions to $K$-context bounded \emph{partial solutions} as follows.

A $K$-partial HTN planning problem (or simply partial problem) is a tuple $P = (D,\tn_I,S)$ where $D$ is a domain, $\tn_I$ is an initial task network (containing a single task) and 
$S = (s_1,g_1),(s_2,g_2),\dots,(s_k,g_k)$ with $k \le K+1$ where
each $(s_i,g_i)$ is a pair of states called the $i^{th}$ initial state and $i^{th}$ goal state respectively.
A valid decomposition tree $\tr = (V,E,r,\prec,\alpha,\beta)$ for $\tn_I$ is said to be a $K$-context bounded partial solution for $P$ if there is a linearization
$L := (t_1,\dots,t_\ell)$ of the leaves of $\tr$ such that each $t_i$ is a primitive task and 
there exist indices $1 \le x_1 <  x_2 <  \dots < x_k = \ell$, called \emph{cut-points} of $L$ such that 
\begin{itemize}
	\item For each $i$, starting from $s_i$, we can execute the actions corresponding to $t_{x_{i-1}+1},t_{x_{i-1}+2},\dots,t_{x_i}$, in that order to reach $g_i$. (We use $x_0$ to mean $0$ here and everywhere else in the paper. The sequence $t_{x_{i-1}+1},t_{x_{i-1}+2},\dots,t_{x_i}$ will be called the $i^{th}$ \emph{interval} of $L$).
	\item Every vertex $v$ in $\tr$ has at most $K+1$ \emph{interval context blocks}, where an interval context block of $v$ is a maximal sequence of consecutive elements of some interval of $L$,
	all of which are in $Y(v)$.
\end{itemize}
In this case, we will also simply say that $L$ is a $K$-context bounded interval linearization.

Intuitively, partial problems and solutions generalize the notion of problems and solutions respectively. Instead of requiring that the entire linearization in a tree can be executed from some initial state to some goal state, we now require that the linearization can be split into $k$ intervals such 
that each interval can be executed to reach the $i^{th}$ goal state $g_i$ from the $i^{th}$ initial state $s_i$. By definition, $\tr$ is a $K$-context bounded solution to a problem $P = (D,\tn_I,s_I,g)$ iff $\tr$ is a $K$-context bounded partial solution for $(D,\tn_I,S)$ where $S = (s_I,g)$. 

We shall now completely characterize the existence of $K$-context bounded partial solutions for a given partial problem. To this end, we need the notion of \emph{composition} of sequences. 

Let $S := (s_1,g_1),\dots,(s_k,g_k)$ with $k \le K+1$ and let
$S[1],S[2],\dots,S[\ell]$ be sequences such that each $S[i] := (s_1[i],g_1[i]),\dots,(s_{k_i}[i],g_{k_i}[i])$ with $k_i \le K+1$ and there is a strict partial order $\prec$ over $S[1],S[2],\dots,S[\ell]$. We say that
$S$ can be obtained by composing $S[1],\dots,S[\ell]$ iff we can arrange the elements
in these sequences in a single sequence $G$ such that 
the following properties are satisfied:
\begin{itemize}
	\item $G$ respects $\prec$: If $S[i] \prec S[i']$ for some $i,i'$ then every $(s_{q}[i],g_q[i])$ appears before every $(s_{q'}[i'],g_{q'}[i'])$ in $G$.
	\item $G$ respects each $S[i]$: If $q < q'$ then $(s_q[i],g_q[i])$ appears before $(s_{q'}[i],g_{q'}[i])$ in $G$.
	\item $G$ can be partitioned into $k$ contiguous subsequences $G_1,\dots,G_k$
	such that the first element in the first pair and the last element in the last pair of each $G_i$
	are $s_i$ and $g_i$ respectively.
	\item Each $G_i$ is a chain: If $(s,g)$ and $(s',g')$ are successive elements in $G_i$ then $g = s'$.
\end{itemize}

The following lemma completely characterizes the existence of partial solutions for a partial problem. It follows by an intricate analysis of the definition of a $K$-context bounded partial solution.

\begin{lemma}\label{lem:partial-solution}
	Let $P = (D,\tn_I,S)$ be a partial problem where $S := (s_1,g_1),\dots,(s_k,g_k)$. There exists a $K$-context bounded partial solution of depth at most $d$ for $P$ iff one of the following two conditions are true:
	\begin{itemize}
		\item $\tn_I$ has a primitive task, $S := (s_1,g_1)$ and the primitive task in $\tn_I$ can be executed from $s_1$ to reach $g_1$.
		\item $\tn_I$ has a compound task and there exists a method $m = (n,\tn)$ with $\tn = (T,\prec,\alpha)$ where $T = \{t_1,\dots,t_\ell\}$ such that the following conditions are satisfied:
		\begin{itemize}
			\item For each $1 \le i \le \ell$, there exists a sequence $S[i] := (s_1[i],g_1[i]), \dots, (s_{k_i}[i],g_{k_i}[i])$ with $k_i \le K+1$ such that there exists a $K$-context bounded partial solution of depth at most $d-1$ for $(D,\tn_i,S[i])$ where $\tn_i$ is the task network containing only the task $t_i$.
			\item $S$ can be obtained by composing $S[1],\dots,S[\ell]$ with the order $\prec'$ given by $S[i] \prec' S[j]$ iff $t_i \prec t_j$.
		\end{itemize}
	\end{itemize}	
\end{lemma}

\begin{proof}[Proof Sketch]
	
	We give a proof sketch here; the full proof can be found in Appendix~\ref{app:partial-solution}.
	
	Since $\tn_I$ contains a single task, its unique task is either primitive or compound.
	If this task is primitive, then the lemma immediately follows. Suppose now that the unique task of $\tn_I$ is a compound task, with name $n$. We prove both directions.
	
	$(\Rightarrow)$ Suppose there is a $K$-context bounded partial solution $\tr = (V,E,r,\prec,\alpha,\beta)$ of depth at most $d$ for $P$, with a $K$-context bounded interval linearization $L := (t_1,\dots,t_\ell)$ and cut-points $1 \le x_1 < \dots < x_k = \ell$. 
	This means that, for each $1 \le j \le k$, the actions of the interval $I_j := (t_{x_{j-1}+1},\dots,t_{x_j})$
	can be executed from the $j^{th}$ initial state $s_j$ to reach the $j^{th}$ goal state $g_j$.
	
	Now, let $\beta(r) = m$ where $m = (n,\tn)$ with $\tn = (T,\prec,\gamma)$ and $T = \{t_1,\dots,t_\ell\}$. Hence, the children of $r$ must be vertices $v_1,\dots,v_\ell$ such that $\alpha(v_i) = \gamma(t_i) := n_i$. 
	
	Fix an $i$ between $1$ and $\ell$. We now construct $S[i]$ as follows: Let $B_1[i], \dots, B_{k_i}[i]$
	be the interval context blocks of $v_i$ in the interval linearization $L$. Since this is a $K$-context bounded interval linearization it follows that $k_i \le K+1$. By definition of a partial solution, each of these blocks $B_j[i]$ is a sequence of consecutive elements inside some interval $I_{f(j)} := (t_{x_{f(j)-1}+1},\dots,t_{x_{f(j)}})$. We know that $I_{f(j)}$ can be executed from $s_{f(j)}$ to reach $g_{f(j)}$. Let $s_j[i], g_j[i]$ be the states reached before and after the block $B_j[i]$ in this execution.
	We then set $S[i] := (s_1[i],g_1[i]),\dots,(s_{k_i}[i],g_{k_i}[i])$. 
	We can then verify that $S[i]$ satisfies both the conditions mentioned in the lemma. Intuitively,
	the first condition is satisfied, because we have precisely picked the starting and ending states of the blocks of each $v_i$ to 
	serve as the starting and goal states of the partial solution. Similarly, the second condition is satisfied by arranging the $S[i]$'s by putting a pair $(s,g)$ next to another pair $(s',g')$ iff
	their corresponding blocks $B, B'$ appear next to each other in $L$.

	$(\Leftarrow)$ Conversely, suppose there is a method $m = (n,\tn)$ with $\tn = (T,\prec,\alpha)$, $T = \{t_1,\dots,t_\ell\}$, together with sequences $S[i]$ and $K$-context bounded partial solutions $\tr_i$ of depth at most $d-1$ for $(D,\tn_i,S[i])$, such that $S$ is a composition of $S[1],\dots,S[\ell]$ under $\prec'$. Form the tree $\tr$ by decomposing the unique task of $\tn_I$ via $m$ and attaching each $\tr_i$ under the corresponding child $v_i$. Then $\tr = (V,E,r,\prec_{\tr},\alpha_{\tr},\beta_{\tr})$ is a valid decomposition tree for $\tn_I$ of depth at most $d$, all of whose leaves are primitive.
	
	We now construct a $K$-context bounded interval linearization $L$ for $\tr$. To this end, we let $L_i = (t_1[i],\dots,t_{\ell_i}[i])$ be the 
	$K$-context bounded interval linearization of each $\tr_i$ that acts as a partial solution for each $S[i]$.
	By definition of a $K$-context bounded partial solution, it follows that
	there exist cut-points $1 \le x_1[i] < \dots < x_{k_i}[i] = \ell_i$ for $L_i$ 
	such that for each $1 \le j \le k_i$, we can execute $t_{x_{j-1}+1}[i],\dots,t_{x_j}[i]$ in that order
	from $s_{j}[i]$ to reach $g_{j}[i]$. We call $(t_{x_{j-1}+1}[i],\dots,t_{x_j}[i])$ the interval
	for $(s_{j}[i],g_j[i])$.
	
	Now, since $S$ is composition of $S[1],\dots,S[\ell]$, we let $G$ be a sequence obtained
	by arranging the elements of $S[1],\dots,S[\ell]$ so that all the four properties of composition are satisfied. Using $G$ we construct a $K$-context bounded interval linearization $L$ of $\tr$ as follows: We replace each pair
	$(s_{j}[i],g_j[i])$ in $G$ with its corresponding interval in $L_i$.
	We now claim that $\tr$, with this sequence $L$ is a $K$-context bounded partial solution for $P$.
	We have to show that 1) $L$ is a linearization, 2) $L$ is $K$-context bounded and 3) $L$ is a partial solution. 
	
	Intuitively, for 1), if $t \prec_{\tr} t'$, then either $t, t'$ appear in the same subtree of some $v_i$ or they appear in different subtrees $v_i, v_j$ (and so $v_i \prec_{\tr} v_j$). In either case, 1) holds because of the first two conditions imposed by composition.
	2) immediately follows, since we have split the task yield of each $v_i$ into at most $k_i \le K+1$ blocks. For 3), we take the cut-points of $L$ to be the precise positions at which $G$ was split into $k$ contiguous subsequences $G_1,\dots,G_k$.  
	This then completes the proof sketch of the lemma. 
\end{proof}

\subsubsection*{Depth of Partial Solutions} The previous lemma completely characterizes the existence of $K$-context bounded partial solutions of depth at most $d$ in terms of $K$-context bounded partial solutions of depth at most $d-1$. However, it does not provide a bound on the depth. Our next lemma does precisely that. To state this lemma, we first set up some notation. For a planning problem $P$, we let
$|P|$ denote the size of $P$, i.e., the number of bits needed to encode $P$ under some standard encoding of facts, names etc. as strings over $\{0,1\}$. With this notation, we now have the following lemma.

\begin{lemma}\label{lem:depth-bound}
	Suppose there is a $K$-context bounded partial solution for a partial problem $P$. Then, there is a $K$-context bounded partial solution for $P$ whose depth is at most $|P| \cdot (K+1) \cdot 2^{|P| \cdot 2(K+1)}$.
\end{lemma}

\begin{proof}[Proof Sketch]
	
	We give a proof sketch here; the full proof can be found in Appendix~\ref{app:depth-bound}.
	
	Let $\tr = (V,E,r,\prec,\alpha,\beta)$ be a $K$-context bounded partial solution for $P = (D,\tn_I,S)$.
	Hence, $\tr$ is a valid decomposition tree with a $K$-context bounded interval linearization $L := (t_1,\dots,t_\ell)$ of its leaves, together with cut-points $1 \le x_1 < \dots < x_k = \ell$, such that each $t_i$ is a primitive task, executing the $i$-th interval from $s_i$ reaches $g_i$
	and each vertex of $\tr$ has at most $K+1$ interval context blocks.
	
	Suppose the depth of $\tr$ is strictly more than $|P| \cdot (K+1) \cdot 2^{|P| \cdot 2(K+1)}$. We then show that its size can be reduced whilst still preserving the property that the new tree is also a $K$-context bounded partial solution for $P$. By repeating this over and over, we reach a $K$-context bounded partial solution for $P$ whose depth is at most $|P| \cdot (K+1) \cdot 2^{|P| \cdot 2(K+1)}$.
	
	To this end, we associate to every vertex $v$ of $\tr$ its \emph{signature} as follows. For any
	interval context block $B$ of $v$ in $L$, we know that there is an interval $I_j := (t_{x_{j-1}+1},\dots,t_{x_j})$ to which it belongs. Let $\mathrm{in}(B)$ and $\mathrm{out}(B)$ be the states reached immediately before and after $B$ while executing $I_j$ from $s_j$. 
	If we list the (at most $K+1$) interval context blocks of $v$ in the order of their appearance in $L$ and record $(\mathrm{in}(B),\mathrm{out}(B))$ for each of them, we get a sequence $S[v] := (s_1,g_1),\dots,(s_{k_v},g_{k_v})$ with $k_v \le K+1$. 
	By definition of a partial solution, it is immediately clear that the subtree of $\tr$ rooted at $v$ is a $K$-context bounded partial solution for the partial problem $(D,\tn_v,S[v])$, where $\tn_v$ is the task network containing only a single task with the name $\alpha(v)$. We call the pair $(\alpha(v),S[v])$ the \emph{signature} of $v$.
	
	Note that each signature is an element of $(N_P \cup N_C) \times \bigcup_{j=1}^{K+1}(2^F \times 2^F)^{j}$, a set of size at most $|P| \cdot (K+1) \cdot 2^{|P| \cdot 2(K+1)}$. Hence, since the depth of $\tr$ is strictly more than $|P| \cdot (K+1) \cdot 2^{|P| \cdot 2(K+1)}$, there must be two nodes $u$ and $v$ with the same signature $(n,(s_1,g_1),\dots,(s_m,g_m))$ such that $u$ is an ancestor of $v$. We now shorten the tree $\tr$ as follows.
	\begin{itemize}
		\item If $u$ is the root vertex $r$, then we simply replace $\tr$ with the subtree of $\tr$ rooted at $v$.
		\item If $u$ is not the root vertex $r$, then let $w$ be the parent of $u$ in $\tr$.
		We then completely remove the subtree rooted at $u$ and replace it with the subtree rooted at $v$,
		thereby making $w$ the new parent of $v$.
	\end{itemize}
	
	Call this new decomposition tree $\tr'$. We now show that $\tr'$ is 1) valid, 2) all of its leaves are primitive tasks, 3) has a $K$-context bounded interval linearization $(t_1',\dots,t_h')$, and 4) this linearization still witnesses a partial solution for $P$, i.e., this linearization can be split using cut-points such that executing the $i$-th interval according to these cut-points from $s_i$ reaches $g_i$. This will prove that $\tr'$ is also a $K$-context bounded partial solution for $P$, thereby proving the lemma.
	
	1) follows from~\cite[Proposition 2]{GeierB11} (note that $\alpha(u) = \alpha(v)$, since $u$ and $v$ have the same signature). 2) follows from the fact that the leaves of $\tr'$ are a subset of the leaves of $\tr$. 
	For 3) and 4), we essentially substitute all of the blocks of $u$ in $L$ with the blocks of $v$ to get a new $K$-context bounded interval linearization, which we can then show acts 
	as a partial solution as well. This then completes the proof sketch of the lemma.
\end{proof}

We are now ready to state our main result of the paper.

\begin{theorem}\label{thm:main}
	For any $K \ge 0$, the $K$-context bounded plan existence problem is EXP-complete.
\end{theorem}

\begin{proof}
	
	\textit{Lower Bound: } First, we prove the lower bound. Fix a $K \ge 0$ and consider any totally-ordered HTN planning problem $P$. Note that if $P$ has a $K$-context bounded solution, then it trivially has a solution as well. 
	For the other direction, by Remark~\ref{remark:totally-ordered}, if $P$ has a solution then it has a 0-context bounded solution. Since any 0-context bounded solution is also a $K$-context bounded solution, it follows that $P$ has a solution iff it has a $K$-context bounded solution.
	Since deciding the existence of a solution for totally-ordered HTN planning problems is EXP-hard~\cite{AlfordBA15},
	it follows that checking the existence of a $K$-context bounded solution is also EXP-hard.
	
	\textit{Upper Bound: } Now we prove the upper bound, using the notion of \emph{alternating Turing machines}. 
		 An alternating Turing machine is syntactically the same as a nondeterministic Turing machine, except that its set of states is partitioned into two, namely existential and universal states. An existential state accepts a given word iff \emph{some run} from that state on the word is accepting. Similarly a universal state accepts a given word iff \emph{all runs} from that
		state on the word are accepting. 
		An alternating polynomial-space Turing machine is an alternating Turing machine that uses polynomial space on all of its runs. 
	It is known that the class of languages accepted by alternating polynomial-space Turing machines is exactly EXP~\cite{ChandraKS81}. Therefore it suffices to give an alternating polynomial-space algorithm for the $K$-context bounded plan existence problem.
	
	Let $P = (D,\tn_I,s_I,g)$ be an HTN planning problem with $D = (F,N_P,N_C,\delta,M)$. By Lemma~\ref{lem:depth-bound}, it follows that if 
	$P$ has a $K$-context bounded solution, then there is one whose depth is at most $\Delta := |P| \cdot (K+1) \cdot 2^{|P| \cdot 2(K+1)}$. Our alternating algorithm will essentially guess a tree of depth at most $\Delta$ by using the characterization given in Lemma~\ref{lem:partial-solution}.
	
		
	More precisely our algorithm works as follows: At each step, it will maintain a name $n \in N_P \cup N_C$, a sequence $S := (s_1,g_1),\dots,(s_k,g_k)$ with $k \le K+1$ and a number $b \le \Delta$.
	Note that all of these elements can be stored in polynomial space (in particular, $b$ can be stored in binary).  Initially, it begins with the name of the unique task in $\tn_I$, the sequence $(s_I,g)$
	and the number $\Delta$. Then, at each step, it does the following: Let $(n,S,b)$ be the currently stored elements with $S := (s_1,g_1),\dots,(s_k,g_k)$.
	\begin{itemize}
		\item If $b < 0$, then it immediately rejects.
		\item Otherwise, if $n$ is primitive, then it checks if $k = 1$ and also checks if $n$ can be executed from $s_1$ to reach $g_1$. If so, it accepts; Otherwise it rejects.
		\item Finally, if $n$ is compound, it first moves to an existential state from where it guesses a method $m$ of the form $(n,\tn)$ where $\tn$ is some $(T,\prec,\alpha)$ with $T = \{t_1,\dots,t_\ell\}$ and $\alpha(t_i) = n_i$ for each $i$. 
		For each $1 \le i \le \ell$, it then guesses a sequence $S[i] := (s_1[i],g_1[i]), \dots, (s_{k_i}[i],g_{k_i}[i])$ with $k_i \le K+1$ and checks if $S$ can be obtained by composing
		$S[1],\dots,S[\ell]$ with the order $\prec'$ given by $S[i] \prec' S[j]$ iff $t_i \prec t_j$.
		If this check does not pass, it rejects. Otherwise, it moves to a universal state with $\ell$ different branches and in the $i^{th}$ branch, it rewrites its tape content
		to $(n_i,S[i],b-1)$ and continues on each universal branch.
	\end{itemize}
	
	By Lemmas~\ref{lem:partial-solution} and~\ref{lem:depth-bound}, the correctness of our algorithm is immediately clear. Furthermore, also note that we only need polynomial space (in both $|P|$ and $K$) to do our computations at each step. The theorem then follows.
\end{proof}

\begin{remark}
	Note that the above upper bound works even in the case where $K$ is given (in unary) as part of the input.
\end{remark}
\section{Context Bounded Planning for Special Classes}\label{sec:special}

We now consider some special classes of HTN planning. First, we consider HTN planning problems $P = (D,\tn_I,s_I,g)$ where
each task network in $D$ as well as $\tn_I$ contains at most one compound task. Such problems are called \emph{one-hole-digging} or simply $\mathbb{H}$ problems~\cite{Behnke24a,ZhangB25}. We now show that
\begin{theorem}\label{thm:one-hole-digging}
	For any $K \ge 0$, $K$-context bounded plan existence for $\mathbb{H}$ problems is PSPACE-complete.	
\end{theorem}

\begin{proof}
	
	\emph{Lower Bound: } It is known that plan existence for totally-ordered
	$\mathbb{H}$ problems is PSPACE-hard~\cite[Theorem 1]{TangB26}. This fact, Remark~\ref{remark:totally-ordered} and the same argument as in Theorem~\ref{thm:main} gives the required lower bound.
	
	\emph{Upper Bound:} For the PSPACE upper bound, we can modify the alternating polynomial-space algorithm given in Theorem~\ref{thm:main} to a non-deterministic polynomial-space algorithm that works exactly like the algorithm in Theorem~\ref{thm:main} except in the case when $n$ is compound. In that case, instead of universally branching to multiple different branches, it explores each of these branches one after another. Since each branch corresponds to a task in the decomposition of a method, it follows that for $\mathbb{H}$ problems, at most one of these branches corresponds to a compound task name, which our algorithm will explore last. The correctness of our algorithm is immediately clear.
	

	To bound the space,	note that the branches corresponding to primitive task names do not need any additional space to be explored. Hence, when the algorithm comes to exploring the last branch, i.e., the branch corresponding to a compound task, it does not have to store anything extra in the tape, apart from just a tuple of the form $(n',S',b-1)$.
	If we then let $T(b)$ denote the space needed to explore from a tuple $(n,S,b)$, then $T(b) = \max(\text{poly}(K|P|),T(b-1))$ with $T(0) = \text{poly}(K|P|)$ for some polynomial $\text{poly}$. Unrolling this equation gives us that the space used is polynomial. By Savitch's theorem, NPSPACE = PSPACE and so the upper bound follows.
\end{proof}

Next, we consider another subclass of HTN planning problems called \emph{tail-recursive}~\cite{AlfordSKN12}.  Formally, an HTN planning problem $P = (D,\tn_I,s_I,g)$ is called \emph{tail-recursive}
if there is a total preorder $\le$ on the task names of $P$ such that the following conditions are satisfied: For any method $m = (c,\tn)$ of $P$ with $\tn = (T,\prec,\alpha)$ we have,
\begin{itemize}
	\item If $\tn$ has a last task $t^\star$, i.e., a task $t^\star$ such that $t \prec t^\star$ for all $t \neq t^\star$, then $\alpha(t^\star) \le c$; and
	\item Every task $t \in T$ that is not the last task satisfies $\alpha(t) < c$.
\end{itemize}

Intuitively, the idea is that $\le$ stratifies names into different strata, such that whenever a  task $t$ gets decomposed, at most one task can be in the same stratum and all the other tasks drop to a smaller stratum. By using the same argument as in the previous theorem (exploring the branches of the alternating algorithm one-by-one and exploring the task $t^\star$ of each method last), we get that

\begin{theorem}\label{thm:tail-recursive}
	For any $K \ge 0$, $K$-context bounded plan existence for tail-recursive problems is PSPACE-complete.	
\end{theorem}
The full proof of this theorem can be found in Appendix~\ref{app:tail-recursive}.

Finally, we say that a problem is \emph{acyclic},
if it is tail-recursive without the existence of last tasks in any methods. We say that a problem is \emph{regular}, if it is an $\mathbb{H}$ problem and the compound task in any method occurs as a last task.
Also, a problem is called \emph{linear} if it is an $\mathbb{H}$ problem and the compound task in every method is ordered with respect to every other task. As a corollary of the above theorems, we get

\begin{corollary}
	For any $K \ge 0$, $K$-context bounded plan existence for acyclic problems, regular problems and linear problems is PSPACE-complete.
\end{corollary}

The lower bound follows from the fact that plan existence for totally-ordered problems of all these classes is PSPACE-hard~\cite{AlfordBA15,TangB26}.

\section{Related Work}

Apart from plan existence, another well-studied problem in planning is the \emph{bounded plan existence} problem, which asks for a solution with at most a given number of primitive tasks~\cite{BackstromJ11,LinOHB24,LauerLB25}. In contrast, context bounded planning limits the number of times each task is paused and not the length of the solution. While any solution with at most $n$ primitive tasks gives an $n$-context bounded solution, the converse is not true: For any $n$, there are problems which admit a 0-context bounded solution, but all of whose solutions must have at least $n$ primitive tasks. 
Indeed, consider the planning problem with facts $f_0,\dots,f_{n+1}$, actions $a_0,\dots,a_n$ (where each $a_i$ replaces $f_i$ with $f_{i+1}$, i.e., $a_i = (\{f_i\},\emptyset,\{f_{i+1}\},\{f_i\})$) and compound tasks $G, X$ such that $G$ either decomposes into two unordered tasks $X, G$ or into a single task $X$, and $X$ decomposes into any single task $a_i$. Starting from the task $G$ and the state $\{f_0\}$, if the goal is $\{f_{n+1}\}$, then it is easy to see that a 0-context bounded solution exists and also that any solution must have at least $n+1$ primitive tasks. Hence, no bound on plan length captures context bounded planning.

Another line of work puts restrictions on the structure of the task networks of the problem, such as the classes mentioned in Section~\ref{sec:special} and also various others~\cite{LauerZHB26, Behnke24a, BrandGMW25}. All of these works restrict the problem itself, whereas context bounded planning restricts the solutions and so can be applied to any problem. For instance, here is a family of problems
which do not fit into any of the classes mentioned in Section~\ref{sec:special}, but admit a solution with a fixed context bound. Fix a $K \ge 1$ and extend the domain of Example~\ref{ex:strict} with an action $R = (\{a_{K+1}\},\emptyset,\{a_1\},\{a_{K+1}\}$ and a compound task $G$. Further, let $S$ now decompose into three tasks $A, B, R$ where $R$ is ordered after the other two, and let $G$ decompose into two unordered tasks $S, G$ or into the single task $S$. Intuitively, task $G$ creates any number of copies of $S$, each of which behaves as in Example~\ref{ex:strict} and then uses $R$ to replace $a_{K+1}$ with $a_1$. 

Suppose we start from the task $G$ and both the initial state and the goal state are $\{a_1\}$. By adapting the reasoning from Example~\ref{ex:strict}, it can be seen that this problem has a $K$-context bounded solution, but no $(K-1)$-context bounded solution. Moreover, since $G$ can create two unordered compound tasks, one of which is $G$ itself, this problem is not totally-ordered and does not belong to any of the other restricted classes from Section~\ref{sec:special}.

\section{Conclusion}

We introduced a novel technique for HTN planning called $K$-context bounded planning. This is 
an infinite family of under-approximations for HTN planning that has totally-ordered planning as a special case at $K=0$. 
We showed that $K$-context bounded plan existence is EXP-complete for every fixed $K$ (and even when $K$ is given in unary in the input) and that the complexity is further lowered to PSPACE-complete
for various subclasses.

When $K$ is given in binary, our algorithms give a 2-EXP upper bound for the general problem and an EXPSPACE upper bound for the subclasses of Section~\ref{sec:special}. Whether these bounds are tight is an interesting open problem.

\bibliography{aaai2027}


\clearpage
\appendix
%

\section{Proof of Lemma~\ref{lem:partial-solution}}\label{app:partial-solution}

\setcounter{lemma}{0}
\begin{lemma}
	Let $P = (D,\tn_I,S)$ be a partial problem where $S := (s_1,g_1),\dots,(s_k,g_k)$. There exists a $K$-context bounded partial solution of depth at most $d$ for $P$ iff one of the following two conditions are true:
	\begin{itemize}
		\item $\tn_I$ has a primitive task, $S := (s_1,g_1)$ and the primitive task in $\tn_I$ can be executed from $s_1$ to reach $g_1$.
		\item $\tn_I$ has a compound task and there exists a method $m = (n,\tn)$ with $\tn = (T,\prec,\alpha)$ where $T = \{t_1,\dots,t_\ell\}$ such that the following conditions are satisfied:
		\begin{itemize}
			\item For each $1 \le i \le \ell$, there exists a sequence $S[i] := (s_1[i],g_1[i]), \dots, (s_{k_i}[i],g_{k_i}[i])$ with $k_i \le K+1$ such that there exists a $K$-context bounded partial solution of depth at most $d-1$ for $(D,\tn_i,S[i])$ where $\tn_i$ is the task network containing only the task $t_i$.
			\item $S$ can be obtained by composing $S[1],\dots,S[\ell]$ with the order $\prec'$ given by $S[i] \prec' S[j]$ iff $t_i \prec t_j$.
		\end{itemize}
	\end{itemize}	
\end{lemma}

\begin{proof}
	Since $\tn_I$ contains a single task, its unique task is either primitive or compound.
	If this task is primitive, then the lemma immediately follows. Suppose now that the unique task of $\tn_I$ is a compound task, with name $n$. We prove both directions.
	
	$(\Rightarrow)$ Suppose there is a $K$-context bounded partial solution $\tr = (V,E,r,\prec,\alpha,\beta)$ of depth at most $d$ for $P$, with a $K$-context bounded interval linearization $L := (t_1,\dots,t_\ell)$ and cut-points $1 \le x_1 < \dots < x_k = \ell$. 
	This means that, for each $1 \le j \le k$, the actions of the interval $I_j := (t_{x_{j-1}+1},\dots,t_{x_j})$
	can be executed from the $j^{th}$ initial state $s_j$ to reach the $j^{th}$ goal state $g_j$.
	
	Now, let $\beta(r) = m$ where $m = (n,\tn)$ with $\tn = (T,\prec,\gamma)$ and $T = \{t_1,\dots,t_\ell\}$. Hence, the children of $r$ must be vertices $v_1,\dots,v_\ell$ such that $\alpha(v_i) = \gamma(t_i) := n_i$. 
	
	Fix an $i$ between $1$ and $\ell$. We now construct $S[i]$ as follows: Let $B_1[i], \dots, B_{k_i}[i]$
	be the interval context blocks of $v_i$ in the interval linearization $L$, listed in the order in which they appear in $L$. Since this is a $K$-context bounded interval linearization it follows that $k_i \le K+1$. By definition of a partial solution, each of these blocks $B_j[i]$ is a sequence of consecutive elements inside some interval $I_{f(j)} := (t_{x_{f(j)-1}+1},\dots,t_{x_{f(j)}})$. We know that $I_{f(j)}$ can be executed from $s_{f(j)}$ to reach $g_{f(j)}$. Let $s_j[i], g_j[i]$ be the states reached before and after the block $B_j[i]$ in this execution.
	We then set $S[i] := (s_1[i],g_1[i]),\dots,(s_{k_i}[i],g_{k_i}[i])$. 
	
	We now verify that $S[i]$ satisfies both the conditions mentioned in the lemma.
	To this end, let $\tr_i$ be the subtree of $\tr$ rooted at $v_i$. Note that each $\tr_i$ has depth at most $d-1$. Moreover, by construction, $\tr_i$ is a valid decomposition tree for $\tn_i$, the task network containing only the task $t_i$. Further, let $L_i$ be the linearization of $\tr_i$ given by restricting the linearization $L$ to only elements of $\tr_i$. Note that $L_i$ is simply the sequence obtained by concatenating the blocks $B_1[i], \dots, B_{k_i}[i]$. We set the cut-points $x_1[i] < \dots < x_{k_i}[i]$ of $L_i$ to be the ending points of each of the blocks $B_1[i], \dots, B_{k_i}[i]$ in $L_i$, so that the $j^{th}$ interval of $L_i$ is exactly the block $B_j[i]$. By definition of $s_j[i]$ and $g_j[i]$, the $j^{th}$ interval of $L_i$ can be executed from $s_j[i]$ to reach $g_j[i]$. 
	Moreover, let $w$ be any vertex of $\tr_i$. Since $Y(w) \subseteq Y(v_i)$, every interval context block of $w$ in $L$ is completely included in some block $B_j[i]$. As each $B_j[i]$ appears as a sequence of consecutive elements both in $L$ and in $L_i$, it follows that the interval context blocks of $w$ in $L_i$ are exactly the interval context blocks of $w$ in $L$, and so there are at most $K+1$ of them. 
	Hence, with this linearization $L_i$ and these cut-points, $\tr_i$ becomes a $K$-context bounded partial solution of depth at most $d-1$ for $(D,\tn_i,S[i])$, thereby proving the first part of the claim.
	
	It remains to check that $S$ is obtained by composing $S[1],\dots,S[\ell]$ under the order $\prec'$ given by $S[i] \prec' S[j]$ iff $t_i \prec t_j$. For this purpose we need to arrange all the elements of $S[1],\dots,S[\ell]$ into a single sequence $G$ satisfying the four properties of composition.
	Note that each $(s,g)$ that appears in any of the $S[i]$ is simply the starting and ending state
	of some corresponding interval context block $B$ of some $v_i$ in the linearization $L$. Also note that every leaf of $\tr$ belongs to exactly one such block. We then simply arrange
	these elements as follows: $(s,g)$ appears before $(s',g')$ iff $B$ appears before $B'$ in $L$ where $B, B'$ are the interval context blocks corresponding to the pairs $(s,g)$ and $(s',g')$. We now show that this arrangement satisfies all the four properties of composition. 
	
	For the first property, suppose $S[i] \prec' S[i']$, i.e., $t_i \prec t_{i'}$. By definition of a decomposition tree, every leaf in $Y(v_i)$ is then ordered before every leaf in $Y(v_{i'})$. Since $L$ is a linearization, every block of $v_i$ appears before every block of $v_{i'}$ in $L$ and so the first property is satisfied. The second property is satisfied, because we have listed the blocks $B_1[i],\dots,B_{k_i}[i]$ of each $v_i$ in the order in which they appear in $L$.
	
	For the third property, note that each interval $I_j$ of $L$ can be written as a sequence of interval context blocks $B_1^j, B_2^j, \dots, B_{h_j}^j$ where each $B_q^j$ is an interval context block of some $v_i$. Correspondingly, we get a partition of $G$ into contiguous subsequences
	$G_1,\dots,G_k$ where each $G_j := (s_1^j,g_1^j),\dots,(s_{h_j}^j,g_{h_j}^j)$ and $(s_q^j,g_q^j)$ is the pair corresponding to the block $B_q^j$. 
	Since $s_1^j$ is the state reached before the first block of $I_j$ and $g_{h_j}^j$ is the state reached after the last block of $I_j$, while executing $I_j$ from $s_j$, it follows that the first element in the first pair and the last element in the last pair of each $G_j$ are precisely $s_j$ and $g_j$ respectively, thereby satisfying the third property. Finally, for the same reason, it follows that each $G_j$ is also a chain, i.e.,
	if $(s,g)$ and $(s',g')$ are successive elements in $G_j$ then $g = s'$, thereby satisfying the fourth property of composition as well.

	$(\Leftarrow)$ Conversely, suppose there is a method $m = (n,\tn)$ with $\tn = (T,\prec,\alpha)$, $T = \{t_1,\dots,t_\ell\}$, together with sequences $S[i]$ and $K$-context bounded partial solutions $\tr_i$ of depth at most $d-1$ for $(D,\tn_i,S[i])$, such that $S$ is a composition of $S[1],\dots,S[\ell]$ under $\prec'$. Form the tree $\tr$ by decomposing the unique task of $\tn_I$ via $m$ and attaching each $\tr_i$ under the corresponding child $v_i$. Then $\tr = (V,E,r,\prec_{\tr},\alpha_{\tr},\beta_{\tr})$ is a valid decomposition tree for $\tn_I$ of depth at most $d$, all of whose leaves are primitive.
	
	We now construct a $K$-context bounded interval linearization $L$ for $\tr$. To this end, we let $L_i = (t_1[i],\dots,t_{\ell_i}[i])$ be the 
	$K$-context bounded interval linearization of each $\tr_i$ that acts as a partial solution for each $S[i]$.
	By definition of a $K$-context bounded partial solution, it follows that
	there exist cut-points $1 \le x_1[i] < \dots < x_{k_i}[i] = \ell_i$ for $L_i$ 
	such that for each $1 \le j \le k_i$, we can execute $t_{x_{j-1}+1}[i],\dots,t_{x_j}[i]$ in that order
	from $s_{j}[i]$ to reach $g_{j}[i]$. We call $(t_{x_{j-1}+1}[i],\dots,t_{x_j}[i])$ the interval
	for $(s_{j}[i],g_j[i])$.
	
	Now, since $S$ is composition of $S[1],\dots,S[\ell]$, we let $G$ be a sequence obtained
	by arranging the elements of $S[1],\dots,S[\ell]$ so that all the four properties of composition are satisfied. Using $G$ we construct a $K$-context bounded interval linearization $L$ of $\tr$ as follows: We replace each pair
	$(s_{j}[i],g_j[i])$ in $G$ with its corresponding interval in $L_i$. 
	Further, recall that by the third property of composition, $G$ can be partitioned into $k$ contiguous subsequences $G_1,\dots,G_k$
	such that the first element in the first pair and the last element in the last pair of each $G_j$
	are $s_j$ and $g_j$ respectively. We take the cut-points of $L$ to be the precise positions at which $G$ was split into $G_1,\dots,G_k$, i.e., the $j^{th}$ interval of $L$ is obtained by replacing each pair in $G_j$ with its corresponding interval.
	We now claim that $\tr$, with this sequence $L$ and these cut-points, is a $K$-context bounded partial solution for $P$.
	We have to show that 1) $L$ is a linearization, 2) $L$ is $K$-context bounded and 3) $L$ is a partial solution. 
	
	For 1), notice that $L$ contains each leaf of $\tr$ exactly once. Now, suppose $t,t'$ are leaves of $\tr$ such that $t \prec_{\tr} t'$. If $t, t'$ are tasks in the same subtree $\tr_i$, then by definition of $L_i$, $t$ appears before $t'$ in $L_i$. By construction of $L$ and by the second property of composition,
	it follows that the same property also holds in $L$. Suppose $t, t'$ belong to two different
	subtrees $\tr_i$ and $\tr_j$. By definition of a decomposition tree, it must be the case that $t_i \prec t_j$. 
	Then, by construction of $L$ and by the first property of composition,
	it follows that $t$ appears before $t'$ in $L$. This proves that $L$ is a linearization of the leaves of $\tr$.
	
	For 2), first note that the interval context blocks of the root $r$ are exactly the $k$ intervals of $L$ and that $k \le K+1$. Next, let $w$ be a vertex of some subtree $\tr_i$. By construction, every interval of $L_i$ appears as a sequence of consecutive elements inside a single interval of $L$. Hence, every interval context block of $w$ in $L_i$ is completely included in some interval context block of $w$ in $L$. Since every leaf in $Y(w)$ belongs to some interval context block of $w$ in $L_i$, it follows that the number of interval context blocks of $w$ in $L$ is at most the number of interval context blocks of $w$ in $L_i$, which is at most $K+1$. This proves that $L$ is a $K$-context bounded interval linearization.
	
	For 3), let $G_j := (p_1,q_1),\dots,(p_h,q_h)$. By construction, the $j^{th}$ interval of $L$ is obtained by concatenating the intervals corresponding to these pairs, and the interval corresponding to each $(p_a,q_a)$ can be executed from $p_a$ to reach $q_a$. By the fourth property of composition, we have $q_a = p_{a+1}$ for each $a < h$ and by the third property of composition, we have $p_1 = s_j$ and $q_h = g_j$. It follows that the $j^{th}$ interval of $L$ can be executed from $s_j$ to reach $g_j$. Hence $L$ satisfies 3) as well, which concludes the proof of the lemma.
\end{proof}

\section{Proof of Lemma~\ref{lem:depth-bound}}\label{app:depth-bound}

\setcounter{lemma}{1}
\begin{lemma}
	Suppose there is a $K$-context bounded partial solution for a partial problem $P$. Then, there is a $K$-context bounded partial solution for $P$ whose depth is at most $|P| \cdot (K+1) \cdot 2^{|P| \cdot 2(K+1)}$.
\end{lemma}

\begin{proof}
	
	Let $\tr = (V,E,r,\prec,\alpha,\beta)$ be a $K$-context bounded partial solution for $P = (D,\tn_I,S)$.
	Hence, $\tr$ is a valid decomposition tree with a $K$-context bounded interval linearization $L := (t_1,\dots,t_\ell)$ of its leaves, together with cut-points $1 \le x_1 < \dots < x_k = \ell$, such that each $t_i$ is a primitive task, executing the $i$-th interval from $s_i$ reaches $g_i$
	and each vertex of $\tr$ has at most $K+1$ interval context blocks.
	
	Suppose the depth of $\tr$ is strictly more than $|P| \cdot (K+1) \cdot 2^{|P| \cdot 2(K+1)}$. We then show that its size can be reduced whilst still preserving the property that the new tree is also a $K$-context bounded partial solution for $P$. By repeating this over and over, we reach a $K$-context bounded partial solution for $P$ whose depth is at most $|P| \cdot (K+1) \cdot 2^{|P| \cdot 2(K+1)}$.
	
	To this end, we associate to every vertex $v$ of $\tr$ its \emph{signature} as follows. For any
	interval context block $B$ of $v$ in $L$, we know that there is an interval $I_j := (t_{x_{j-1}+1},\dots,t_{x_j})$ to which it belongs. Let $\mathrm{in}(B)$ and $\mathrm{out}(B)$ be the states reached immediately before and after $B$ while executing $I_j$ from $s_j$. 
	If we list the (at most $K+1$) interval context blocks of $v$ in the order of their appearance in $L$ and record $(\mathrm{in}(B),\mathrm{out}(B))$ for each of them, we get a sequence $S[v] := (s_1,g_1),\dots,(s_{k_v},g_{k_v})$ with $k_v \le K+1$. 
	By definition of a partial solution, it is immediately clear that the subtree of $\tr$ rooted at $v$ is a $K$-context bounded partial solution for the partial problem $(D,\tn_v,S[v])$, where $\tn_v$ is the task network containing only a single task with the name $\alpha(v)$. We call the pair $(\alpha(v),S[v])$ the \emph{signature} of $v$.
	
	Note that each signature is an element of $(N_P \cup N_C) \times \bigcup_{j=1}^{K+1}(2^F \times 2^F)^{j}$, a set of size at most $|P| \cdot (K+1) \cdot 2^{|P| \cdot 2(K+1)}$. Hence, since the depth of $\tr$ is strictly more than $|P| \cdot (K+1) \cdot 2^{|P| \cdot 2(K+1)}$, there must be two nodes $u$ and $v$ with the same signature $(n,(s_1,g_1),\dots,(s_m,g_m))$ such that $u$ is an ancestor of $v$. We now shorten the tree $\tr$ as follows.
	\begin{itemize}
		\item If $u$ is the root vertex $r$, then we simply replace $\tr$ with the subtree of $\tr$ rooted at $v$.
		\item If $u$ is not the root vertex $r$, then let $w$ be the parent of $u$ in $\tr$.
		We then completely remove the subtree rooted at $u$ and replace it with the subtree rooted at $v$,
		thereby making $w$ the new parent of $v$.
	\end{itemize}
	
	Call this new decomposition tree $\tr'$. We now show that $\tr'$ is 1) valid, 2) all of its leaves are primitive tasks, 3) has a $K$-context bounded interval linearization $(t_1',\dots,t_h')$, and 4) this linearization still witnesses a partial solution for $P$, i.e., this linearization can be split using cut-points such that executing the $i$-th interval according to these cut-points from $s_i$ reaches $g_i$. This will prove that $\tr'$ is also a $K$-context bounded partial solution for $P$, thereby proving the lemma.
	
	If $u$ is the root vertex $r$, then the interval context blocks of $u$ are exactly the intervals of $L$ and so $S[u] = S$. Since $u$ and $v$ have the same signature, it follows that $\tr'$, which is the subtree of $\tr$ rooted at $v$, is a $K$-context bounded partial solution for $(D,\tn_v,S)$ and hence for $P$. So, for the rest of the proof, we assume that $u$ is not the root vertex.
	
	1) follows from~\cite[Proposition 2]{GeierB11} (note that $\alpha(u) = \alpha(v)$, since $u$ and $v$ have the same signature). 2) follows from the fact that the leaves of $\tr'$ are a subset of the leaves of $\tr$. 
	
	For 3), let $B_1^u,\dots,B_m^u$ (resp. $B_1^v,\dots,B_m^v$) be the interval context blocks of $u$ (resp. $v$) in $L$, listed in the order of their appearance in $L$. (Note that $u$ and $v$ have the same number of interval context blocks, since they have the same signature.) We then remove each block $B_i^u$ from $L$ and replace it with the block $B_i^v$. We call this new sequence $L' = (t_1',\dots,t_h')$. Note that every interval of $L$ is of the form 
	$S_1B_{i_1}^uS_2B_{i_2}^u\dots S_jB_{i_j}^uS_{j+1}$ where each $S_q$ is a (possibly empty) sequence of leaves which are not in $Y(u)$. Since interval context blocks are maximal, the sequences $S_2,\dots,S_j$ are non-empty. We take the cut-points of $L'$ to be such that the corresponding interval of $L'$ is $S_1B_{i_1}^vS_2B_{i_2}^v\dots S_jB_{i_j}^vS_{j+1}$.
	
	We first claim that $L'$ is a linearization of the leaves of $\tr'$. Indeed, it is easy to see that $L'$ contains every leaf of $\tr'$ exactly once. Next, suppose there are two leaves $t, t'$ of $\tr'$ such that $t$ is ordered before $t'$ in $\tr'$. We consider multiple cases: Suppose $t, t'$ are both not in the task yield of $v$ or are both in the task yield of $v$. Then $t$ is also ordered before $t'$ in $\tr$ and so $t$ appears before $t'$ in $L$. By construction, it follows that $t$ appears before $t'$ in $L'$ as well. On the other hand, suppose $t$ is in the task yield of $v$, but $t'$ is not. Since $t'$ is a leaf of $\tr'$, it follows that $t'$ is not in the task yield of $u$ as well. Since $t$ is ordered before $t'$ in $\tr'$, by definition of a decomposition tree, there must be an ancestor $z$ of $w$ (possibly $w$ itself) with two children $c, c'$ such that $c$ is ordered before $c'$ by the method $\beta(z)$, $v$ is in the subtree of $c$ in $\tr'$ and $t'$ is in the subtree of $c'$. Since $v$ takes the place of $u$ in $\tr'$, this means that every leaf in the task yield of $u$ is ordered before $t'$ in $\tr$. Hence, every block $B_i^u$ appears before $t'$ in $L$ and so every block $B_i^v$ appears before $t'$ in $L'$. In particular, $t$ appears before $t'$ in $L'$. The case when $t'$ is in the task yield of $v$, but $t$ is not, is similar. This proves that $L'$ is a linearization of the leaves of $\tr'$.
	
	Next, we show that every vertex $z$ of $\tr'$ has the same number of interval context blocks in $L'$ as it has in $L$. We consider three cases: Suppose $z$ is in the subtree rooted at $v$. Then every interval context block of $z$ in $L$ is completely included in some block $B_i^v$. Since each $B_i^v$ appears as a sequence of consecutive elements inside a single interval of $L'$ and since no two of these blocks appear next to each other inside an interval of $L'$, the interval context blocks of $z$ in $L'$ are the same as the ones in $L$. Suppose $z$ is neither in the subtree rooted at $v$ nor an ancestor of $v$ in $\tr'$. Then the task yield of $z$ does not contain any leaf from $Y(u)$ and so every interval context block of $z$ in $L$ is completely included in some sequence $S_q$ of some interval of $L$. Since these sequences remain as they are in $L'$, the interval context blocks of $z$ in $L'$ are once again the same as the ones in $L$. Finally, suppose $z$ is an ancestor of $v$ in $\tr'$ and hence an ancestor of $u$ in $\tr$. If $B$ is an interval context block of $z$ in $L$ which does not contain any leaf from $Y(u)$, then $B$ remains exactly as it is in $L'$. On the other hand, if $B$ contains a leaf from $Y(u)$, then $B$ must be of the form $S_1'B_{i_1}^uS_2'B_{i_2}^u \dots S_j'B_{i_j}^uS_{j+1}'$. Then, in $L'$, this block is replaced by $S_1'B_{i_1}^vS_2'B_{i_2}^v\dots S_j'B_{i_j}^vS_{j+1}'$, which is an interval context block of $z$ in $L'$. In all the three cases, the number of interval context blocks of $z$ in $L'$ and in $L$ are the same. It follows that $L'$ is a $K$-context bounded interval linearization as well. Hence, the third condition is satisfied.

	For the fourth condition, recall that if the $i^{th}$ interval of $L$
	is of the form $S_1B_{i_1}^uS_2B_{i_2}^u\dots S_jB_{i_j}^uS_{j+1}$, then
	the $i^{th}$ interval of $L'$ is of the form 
	$S_1B_{i_1}^vS_2B_{i_2}^v\dots S_jB_{i_j}^vS_{j+1}$. Since $u$ and $v$ have the same signature, for each $q$, we have $\mathrm{in}(B_q^u) = \mathrm{in}(B_q^v)$ and $\mathrm{out}(B_q^u) = \mathrm{out}(B_q^v)$. Moreover, by definition, each block $B_q^v$ can be executed from $\mathrm{in}(B_q^v)$ to reach $\mathrm{out}(B_q^v)$. 
	Hence, since the execution of the $i^{th}$ interval of $L$ reaches $g_i$ from $s_i$, 
	so does the execution of the $i^{th}$ interval of $L'$. Hence, the fourth condition
	is satisfied, which completes the proof.
\end{proof}

\section{Proof of Theorem~\ref{thm:tail-recursive}}\label{app:tail-recursive}

\setcounter{theorem}{2}
\begin{theorem}
	For any $K \ge 0$, $K$-context bounded plan existence for tail-recursive problems is PSPACE-complete.	
\end{theorem}

\begin{proof}
	\emph{Lower Bound: } It is known that plan existence for totally-ordered tail-recursive problems is PSPACE-hard~\cite[Theorem 3.7]{AlfordBA15}. This fact, Remark~\ref{remark:totally-ordered} and the same argument as in Theorem~\ref{thm:main} gives the required lower bound. 
	
	\emph{Upper Bound: } To describe our upper bound, we set up some notation.
	Let $P$ be a tail-recursive problem with its total preorder on the task names given by $\le$.
	We say that $a \equiv b$ iff $a \le b \le a$. Note that $\equiv$ is 
	an equivalence relation. In this way, $\le$ becomes a total order on the equivalence classes of $\equiv$, i.e., if $[a], [b]$ are two different equivalence classes of $\equiv$ then either $a < b$ or $b < a$ and so correspondingly we can set $[a] < [b]$ or $[b] < [a]$. Therefore, we can arrange
	the equivalence classes of $\equiv$ as $E_0 < E_1 < \dots < E_r$ where $r \le |P|$
	and we call each $E_i$ a stratum. 
	Given a task name $a$ belonging to $E_i$, we say that $i$ is the rank of $a$.
	
	We now modify the alternating algorithm given in Theorem~\ref{thm:main} to a non-deterministic algorithm, in the same way as in Theorem~\ref{thm:one-hole-digging}: When the algorithm has a compound task name $n$ on its tape, instead of universally branching to multiple different branches, it explores each of these branches one after another. Since each branch corresponds to a task in the decomposition of a method, it follows that for tail-recursive problems, 
	all but one of these branches descend to a smaller stratum than that of $n$ and the remaining branch, i.e., the branch corresponding to the last task (if it exists), 
	can either be in the same stratum as $n$ or descend to a smaller stratum. Our algorithm will explore the branch corresponding to the last task at the very end. The correctness of our algorithm is immediately clear.
	
	To bound the space, let $T(r,b)$ denote the space needed by our algorithm to explore from a tuple of the form $(n,S,b)$ on its tape where $r$ is the rank of $n$. By the same reasoning as in Theorem~\ref{thm:one-hole-digging}, 
	it follows that $T(r,b) = \max(T(r-1,b-1) + \text{poly}(K|P|),T(r,b-1))$ with $T(0,b) = T(r,0) = \text{poly}(K|P|)$ for some polynomial $\text{poly}$. Since the rank of a task name can be at most $|P|$, unrolling this equation gives us that the space used is at most $(|P|+1) \cdot \text{poly}(K|P|)$, which is polynomial. By Savitch's theorem, NPSPACE = PSPACE and so the upper bound follows.
\end{proof}

\end{document}